\documentclass[10pt,twocolumn,letterpaper]{article}
\usepackage[pagenumbers]{cvpr}

\usepackage{array}
\usepackage{multirow}
\usepackage{colortbl}
\definecolor{oursblue}{RGB}{230,242,252}
\definecolor{tablehead}{RGB}{241,244,247}
\definecolor{tablesection}{RGB}{247,249,251}
\definecolor{cvprblue}{rgb}{0.21,0.49,0.74}
\usepackage[pagebackref,breaklinks,colorlinks,allcolors=cvprblue]{hyperref}

\usepackage[T1]{fontenc}
\definecolor{cvprblue}{rgb}{0.21,0.49,0.74}
\usepackage[pagebackref,breaklinks,colorlinks,allcolors=cvprblue]{hyperref}
\usepackage{fvextra}

\def\confName{CVPR}
\def\confYear{2027}

\author{Tongtong Feng, Binwei Zhang, Jingyan Shi, Xin Wang$^{*}$, Wenwu Zhu$^{*}$\\
Department of Computer Science and Technology, BNRist, Tsinghua University, China}

\title{AerialWAM: Reconstructive Aerial World Action Model \\ for Open-world Semantic-level Object-goal Search}
\begin{document}
\makeatletter
\apptocmd{\@maketitle}{%
\begin{minipage}{\textwidth}
\captionsetup{hypcap=false}
\centering
\includegraphics[width=\textwidth]{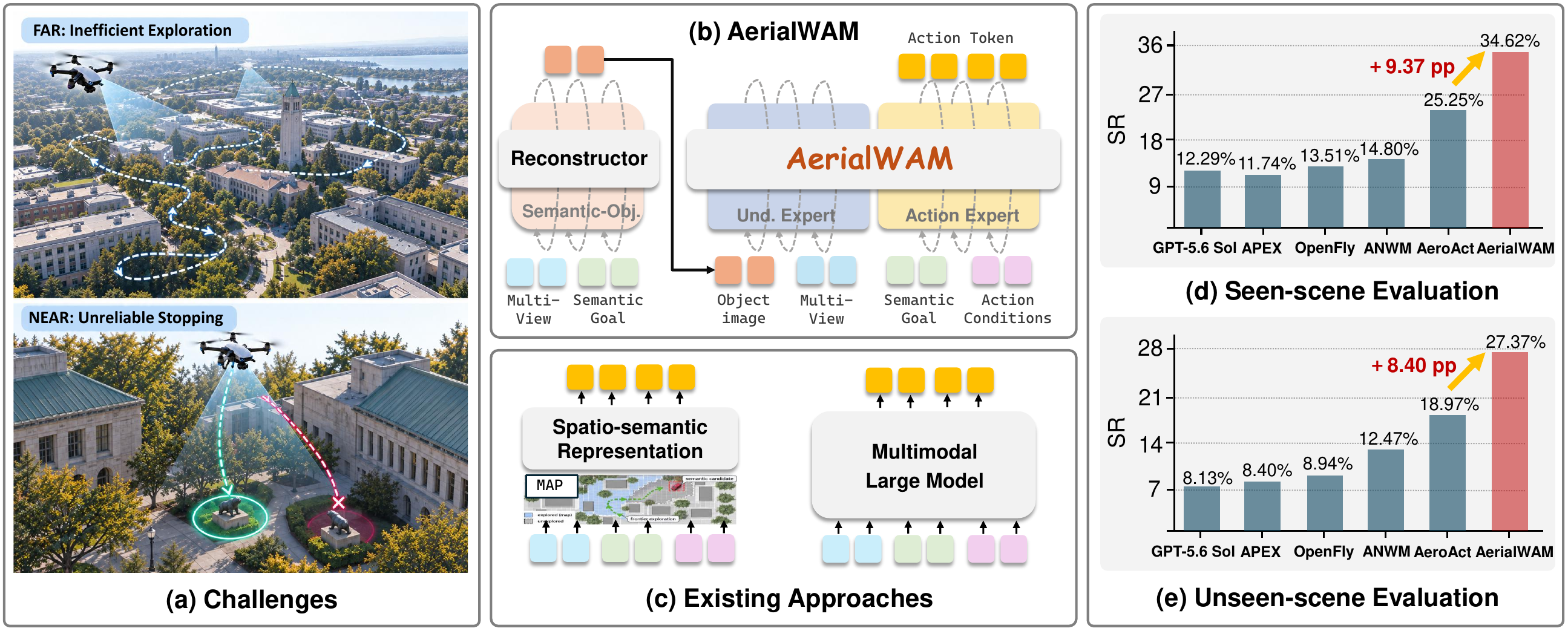}
\captionof{figure}{AerialWAM for open-world semantic-level object-goal search. (a) The challenges of existing approaches: inefficient exploration when the object remains out of view, and unreliable stopping with ambiguous object identification among nearby lookalikes. (b) The framework of AerialWAM. (c) The framework of existing approaches: the left shows spatio-semantic representation-based approaches, and the right shows multimodal large model-based approaches. pp: percentage points. On the UAV-ON benchmark, AerialWAM outperforms existing approaches in success rate by (d) 9.37 pp in seen scenes and (e) 8.40 pp in unseen scenes.}
\label{fig:overview}
\end{minipage}\par\medskip
}{}{\PackageError{aerialwam}{Cannot add first-page overview}{}}
\makeatother
\maketitle
\begin{abstract}
Open-world semantic-level object-goal search is an important yet challenging task for aerial agents. Existing approaches rely on spatio-semantic representations and multimodal large models to reason over historical observations but fail to maintain semantic-object alignment during long-horizon search. These approaches face two key challenges: inefficient exploration when the object remains out of view, and unreliable stopping with ambiguous object identification among nearby lookalikes. To address these challenges, we present AerialWAM, the first reconstructive aerial world action model, which can autonomously search for semantic-level object-goals with a closed-loop semantic-object reconstructor. Specifically, AerialWAM first constructs an aerial world action model that couples semantic understanding and action generation through an object-conditioned Mixture-of-Transformers for long-horizon prediction and action execution. We further design a semantic-object reconstructor that generates a goal-centric object image from current observations and the semantic description, providing an explicit visual representation of the search goal. Each new observation triggers reconstruction, and the resulting image conditions the world action model’s next flight or stopping decision, forming a closed loop that maintains semantic-object alignment throughout search. We conducted extensive experiments on UAV-ON, AerialDojo-200K, and real-world environments. The results show that AerialWAM outperforms existing approaches in success rate by 9.37 points in seen scenes and 8.40 points in unseen scenes on the UAV-ON benchmark.
\end{abstract}

\section{Introduction}
\label{sec:intro}
Open-world Semantic-level Object-Goal Search (SemanticOGS)~\citep{aerialdojo} requires aerial agents to autonomously search for objects through semantic goal-driven long-horizon exploration in an unknown, large-scale, and unstructured three-dimensional environment, and to actively stop when onboard observations match the object description. Unlike aerial Vision-and-Language Navigation (VLN), which relies on detailed, step-by-step route instructions that constrain how the aerial agent should travel~\citep{worldvln}, SemanticOGS provides only a high-level, open-ended semantic goal and requires the agent to autonomously explore. SemanticOGS has broad potential applications in search and rescue~\citep{feng2024u2udata}, infrastructure inspection~\citep{feng2026u2udata+}, and autonomous delivery~\citep{wang2026autonomous}, where operators may specify the object without knowing its exact location or providing a complete flight route.

On the one hand, existing aerial agents have made remarkable progress by utilizing spatio-semantic representations, such as semantic maps~\citep {zhou2026octmem,kim2025raven}, scene graphs~\citep {gai2026ussnav}, and value maps~\citep{apex}, to organize memories and plan over explored regions, frontiers, and object candidates. On the other hand, recent studies demonstrate that multimodal large models can leverage high-level semantic reasoning to interpret semantic goals~\citep{uavon}, assess object candidates~\citep{pardyl2025flysearch}, and guide search decisions~\citep{wang2025openuav}. In essence, spatio-semantic representations provide persistent spatial memory and value-aware exploration, whereas vision-language reasoning enables open-vocabulary goal grounding and object-conditioned decision making.

Nevertheless, existing approaches rely on historical observations, failing to maintain semantic-object alignment during long-horizon search in open-world environments. This problem leads to two key challenges: 1) \emph{inefficient exploration}: aerial agents must decide where to explore and how to fly while the object remains out of view, which leaves long-horizon search unguided; and 2) \emph{unreliable stopping}: Aerial agents must determine whether an observed target is the requested object, and ambiguous semantic grounding hinders precise object identification with nearby lookalikes. Long-horizon search and nearby lookalikes make this task particularly difficult.

To address these challenges, we present AerialWAM, as shown in Figure \ref{fig:overview}, the first reconstructive aerial world action model, which can autonomously search for semantic-level object-goals with a closed-loop semantic-object reconstructor. Specifically, AerialWAM first constructs an aerial world action model that couples semantic understanding and action generation through an object-conditioned Mixture-of-Transformers for long-horizon prediction and action execution. We further design a semantic-object reconstructor that generates a goal-centric object image from current observations and the semantic description, providing an explicit visual representation of the search goal. Each new observation triggers reconstruction, and the resulting image conditions the world action model’s next flight or stopping decision, forming a closed loop that maintains semantic-object alignment throughout search. 

We conducted extensive experiments on UAV-ON~\cite{uavon} and AerialDojo-200K~\cite{aerialdojo}, two large-scale open-world aerial SemanticOGS benchmarks. On the UAV-ON benchmark, AerialWAM outperforms existing approaches in success rate by 9.37 points in seen scenes and 8.40 points in unseen scenes. On the AerialDojo-200K benchmark, AerialWAM outperforms existing approaches in success rate by 8.25 points in seen scenes and 4.29 points in unseen scenes. We also validated AerialWAM in real-world environments, demonstrating its ability to perform this task effectively. The contributions are summarized as follows:

\begin{itemize}
    \item We propose AerialWAM, the first reconstructive aerial world action model, which can autonomously search for open-world semantic-level object-goals.
    \item We design a semantic-object reconstructor for AerialWAM, building an observation-reconstruction-action closed-loop that maintains semantic-object alignment throughout search.
    \item We evaluate AerialWAM on UAV-ON, AerialDojo-200K, and real-world environments. The results show that AerialWAM outperforms existing approaches in seen scenes and unseen scenes.
\end{itemize}
\section{Related Work}
\paragraph{Open-world aerial Semantic-level Object-Goal Search (SemanticOGS).}
Open-world aerial SemanticOGS \cite{aerialdojo} asks an aerial agent to infer where to fly, which evidence to retain, and when to stop from a semantic description alone. Existing methods fall into two complementary groups. Spatio-semantic representation-based approaches \cite{feng2025embodied} maintain persistent spatial evidence: OctMem-Agent~\citep{zhou2026octmem} aggregates RGB-D observations in an octree memory; APEX~\citep{apex} separates attraction, exploration, and obstacle memories; RAVEN~\citep{kim2025raven} constructs a semantic voxel-ray representation for behavior adaptation; USS-Nav~\citep{gai2026ussnav} builds a unified spatio-semantic scene graph; and GoalSwarm~\citep{james2026goalswarm} shares occupancy and value information across aerial agents. These representations support frontier selection, spatial coverage, and reuse of observations after a target leaves the field of view. Multimodal large model-based approaches \cite{feng2026self} address the semantic side: UAV-ON~\citep{uavon} establishes the aerial object-goal setting and its AOA baseline; FlySearch~\citep{pardyl2025flysearch} studies VLM-controlled exploration; UAV-Need-Help~\citep{wang2025openuav} studies assistant-guided search; PRPSearcher~\citep{ji2025cityavos} combines multimodal reasoning with spatial search; and AirHunt~\citep{chen2026airhunt} couples VLM semantics with continuous planning. Nevertheless, existing approaches rely on historical observations, failing to maintain semantic-object alignment during long-horizon search~\citep{feng2025evolvingagent}. AerialWAM addresses these challenges with a reconstructive aerial world action model, which can autonomously search for the object with semantic-object alignment.

\vspace{-0.3cm}
\paragraph{World action models.}
World action models select actions using predicted consequences rather than the current view alone. UWM~\citep{zhu2025uwm} couples video and action diffusion; Motus~\citep{bi2026motus} separates specialized experts for multimodal action generation; and MobileWAM~\citep{fan2026mobilewam} extends a world-action interface to mobile manipulation. EvolvingAgent~\citep{feng2026evolvingagent} studies continual planner-controller-reflector updates in an embodied world model, while RoG~\citep{chi2025rog} uses reflection and feedback to improve embodied video prediction. ReconVLA~\citep{song2026reconvla} is especially relevant to target grounding because it reconstructs an instructed manipulation region as an auxiliary visual signal; AerialWAM differs in returning the reconstructed semantic-object image to the online policy at every observation update. In aerial settings, ANWM~\citep{anwm} predicts action-conditioned latent dynamics, WorldFly~\citep{worldfly} couples future visual prediction with navigation actions, and WorldVLN~\citep{worldvln} performs autoregressive world-action prediction for aerial vision-language navigation. OpenFly~\citep{openfly} introduces a keyframe-aware agent that follows language instructions using current observations and visual history. AeroAct~\citep{aeroact} uses future visual prediction as training supervision to generate executable flight trajectories. However, these models use routes, waypoints, or movement instructions \cite{han2024u2usim}, whereas SemanticOGS requires open-world exploration. AerialWAM solves this problem through a two-expert Mixture-of-Transformers and an observation-reconstruction-action closed loop.

\section{Method}
\begin{figure*}[t]
\centering
\includegraphics[width=\linewidth]{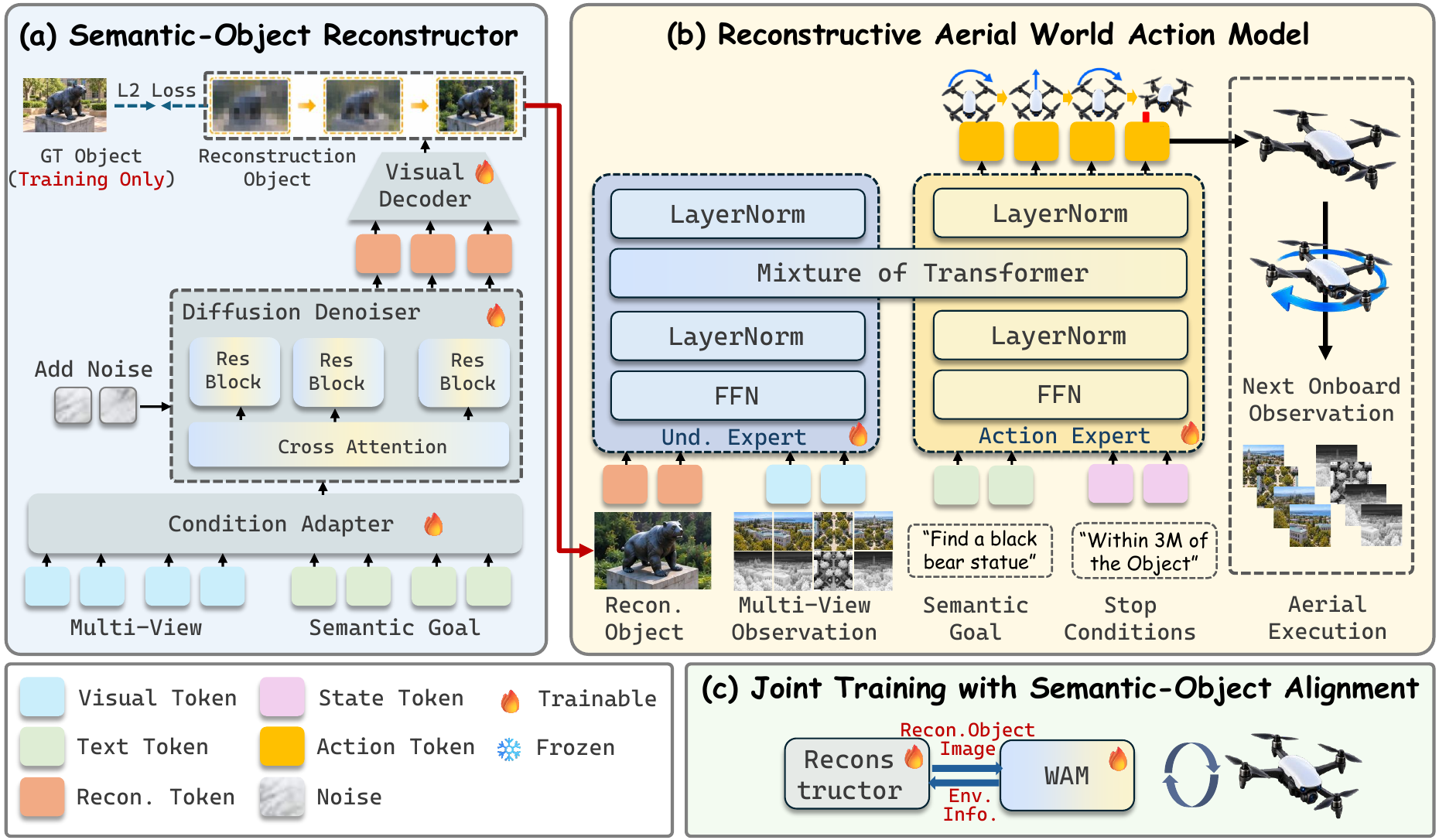}
\caption{The overview of AerialWAM. (a) The semantic-object reconstructor generates a goal-centric object image from the semantic goal and current multi-view observation; the ground-truth object crop is used only for training. (b) The reconstructive aerial world action model couples an understanding expert and an action expert, jointly predicting future visual representations and generating the next flight or stopping action. (c) Joint training feeds each reconstructed object image back to the WAM, forming an observation-reconstruction-action loop to support semantic-object alignment throughout search.}
\label{fig:overview_method}
\vspace{-0.3cm}
\end{figure*}

AerialWAM addresses open-world aerial SemanticOGS by building a reconstructive aerial world action model with a closed-loop semantic-object reconstructor (Sec. \ref{Pre}). As shown in Figure \ref{fig:overview_method}, we train AerialWAM in three stages. (1) We train a semantic-object reconstructor to generate an object image from current observations and the semantic description, providing an explicit visual representation of the object being sought (Sec. \ref{Recon}); (2) we train an aerial world action model to couple semantic understanding and action generation through an object-conditioned Mixture-of-Transformers, jointly predicting future visual representations and generating the next flight or stopping action (Sec. \ref{WAM}); and (3) we jointly optimize both modules through the observation-reconstruction-action loop: each new observation updates the reconstructed target, which conditions the next world-action prediction together with observed visual evidence (Sec. \ref{JOINT}). This joint training combines search-success rewards with the reconstruction loss to support semantic-object alignment throughout search.

\subsection{Problem Definition}
\label{Pre}
\paragraph{Open-world aerial SemanticOGS} Given a semantic description $g$, an aerial agent autonomously searches for the object $O^\star$ through semantic goal-driven long-horizon exploration without collision in an unknown, large-scale, and unstructured three-dimensional environment, and actively stops when onboard observations match the object description within a valid distance~\cite{uavon,aerialdojo}. Throughout training and deployment, the object is specified only by its semantic description; no reference images, coordinates, or step-by-step search instructions are provided.

At step $t$, let $I_t=\{I_t^{(v)}\}_{v=1}^{V}$ denote synchronized onboard RGB views; $L$ denote the history length; $\pi_{\theta}$ denote the search model; and $\mathcal A=\mathcal A_{\mathrm{fly}}\cup\{\textsc{Stop}\}$ denote the action space, where $\mathcal A_{\mathrm{fly}}$ contains the parameterized flight commands and $\{\textsc{Stop}\}$ denotes active stopping. The history records $\mathcal H_t$, action selection $a_t$, and observation change $I_{t} \rightarrow I_{t+1}$ are as follows:
\begin{equation}
\begin{aligned}
\mathcal H_t&=(I_{t-L+1:t},a_{t-L+1:t-1}),\\
a_t&\sim\pi_{\theta}(\cdot\mid\mathcal H_t,g),\\
I_{t+1}&\sim P(\cdot\mid\mathcal H_t,a_t).
\end{aligned}
\end{equation}

An episode $\tau$ is successful if, within the maximum allowed number of steps, the aerial agent actively stops within the success radius $r$ of the requested object $O^\star$ without any collision during the episode. The objective of this task is to maximize the success
rate across episodes:
\begin{equation}
\begin{aligned}
\max_{\pi_{\theta}}\quad J(\pi_{\theta})
&= \frac{1}{N}\sum_{i=1}^{N}R(\tau_i),\\
R(\tau)
&= (1-c_T)\,
\mathbf{1}[a_T=\textsc{Stop}]\,
\mathbf{1}[d_T(O^\star)\leq r],
\end{aligned}
\label{eq:task-success}
\end{equation}
where $N$ is the number of evaluated episodes and $R(\tau)\in\{0,1\}$ indicates whether episode $\tau$ succeeds. At the terminal step $T$, $a_T$ is the agent's final action and $d_T(O^\star)$ is its Euclidean distance to the requested object. The indicator $c_T$ equals one if a collision occurs or the agent fails to stop within the maximum allowed steps, and zero otherwise, while $r$ denotes the success radius.

\subsection{Semantic-Object Reconstructor}
\label{Recon}
The semantic-object reconstructor in Figure~\ref{fig:overview_method}(a) generates an object image $\hat x_t$ from the current multi-view observation $I_t$ and task description $g$, providing a visual condition for the WAM even before the object is visible. Let $\mathcal E_I$ and $\mathcal T$ denote visual and text encoders of the multi-view observation and task description, respectively. Let $x^\star$ denote a ground-truth object crop constructed from the annotated object during training, and let $z_0^\star=\mathcal E_{\mathrm{obj}}(x^\star)$ be its visual-token representation. The crop $x^\star$ is used only for reconstruction supervision
and is never provided as a task input or a conditioning input
to the search policy.

The trainable condition adapter $\mathcal R_\phi$ combines $\mathcal E_I(I_t)$ and $\mathcal T(g)$ to produce the reconstruction condition $c_t^R$ at step $t$:
\begin{equation}
c_t^R=\mathcal R_\phi\!\left(\mathcal E_I(I_t),\mathcal T(g)\right).
\label{eq:recon_condition_v2}
\end{equation}

The trainable diffusion denoiser attends to $c_t^R$ through cross-attention. Following noise-prediction diffusion~\citep{ho2020ddpm,rombach2022ldm}, for diffusion step $n$, the forward process is:
\begin{equation}
z_n=\sqrt{\bar\alpha_n}\,z_0^\star
+\sqrt{1-\bar\alpha_n}\,\epsilon,
\quad\epsilon\sim\mathcal N(0,\mathbf I),
\label{eq:diffusion_forward_v2}
\end{equation}
where $\bar\alpha_n$ is the cumulative signal retention factor
at diffusion step $n$, determined by a fixed noise schedule. From the predicted noise $\epsilon_\phi(z_n,c_t^R,n)$, the visual decoder $\mathcal D_\phi$ converts the denoised latent into the reconstructed image:
\begin{equation}
\begin{aligned}
\hat z_{0,t}^{(n)}
&=\frac{z_n-\sqrt{1-\bar\alpha_n}\,
\epsilon_\phi(z_n,c_t^R,n)}{\sqrt{\bar\alpha_n}},\\
\hat x_t^{(n)}&=\mathcal D_\phi\!\left(\hat z_{0,t}^{(n)}\right).
\end{aligned}
\label{eq:recon_image_v2}
\end{equation}

The reconstruction objective combines the noise loss and the image loss:
\begin{align}
\mathcal L_{\rm rec}
&=\mathcal L_{\mathrm{noise}}+\lambda_{\mathrm{img}}\mathcal L_{\mathrm{img}}, \\
\mathcal L_{\mathrm{noise}}&=\mathbb E_{n,\epsilon}\!\left[\|\epsilon_\phi(z_n,c_t^R,n)-\epsilon\|_2^2\right],\\
\mathcal L_{\mathrm{img}}&=\mathbb E_{n,\epsilon} \!\left[\|\hat x_t^{(n)}-x^\star\|_2^2\right],
\label{eq:reconstruction-loss}
\end{align}
where $\lambda_{\mathrm{img}}>0$ weights image reconstruction relative to noise prediction. The reconstructor minimizes $\mathcal L_{\mathrm{rec}}$ over the condition adapter, denoiser, and visual decoder, collectively parameterized by $\phi$, while keeping the encoders fixed.

At inference, $\hat x_t$ is the reconstructed object image generated by the complete reverse-diffusion sampler from the current $I_t$ and $g$, with no access to $x^\star$. Because $I_t$ changes after every executed action, the reconstructed object image is updated at every loop iteration without introducing a privileged object crop or object coordinate.

\subsection{Reconstructive Aerial World Action Model}
\label{WAM}
The reconstructed aerial world action model in Figure~\ref{fig:overview_method}(b) couples an understanding expert and an action expert through an object-conditioned Mixture of Transformer (MoT). Both experts receive four inputs: the reconstructed object image $\hat x_t$, multi-view observations $I_t$, the semantic goal $g$, and stopping conditions $s$. The first two inputs are encoded by the fixed visual encoder $\mathcal E_I$, while the latter two are encoded by the fixed text encoder $\mathcal T$, as in Sec.~\ref{Recon}. Stopping conditions specify known rules (e.g., without collision, active stopping, success radius, the maximum steps), without revealing object coordinates or distances.

Each expert retains its own projections and feed-forward layers, exchanging information through attention:
\begin{equation}
Y_e=\operatorname{softmax}\!\left(\frac{Q_eK^\top}{\sqrt d}+M_e\right)V,
\label{eq:wam-attention}
\end{equation}
where $e\in\{u,a\}$ indexes the experts, $K=[K_u;K_a]$ and $V=[V_u;V_a]$. Queries, keys, and values are expert-specific projections of preceding-layer states; $d$ is the head width and $M_e$ masks padding. Multi-head outputs are projected back to the hidden width before residual updates.

After interaction between the two experts, the action expert outputs the next-action distribution:
\begin{equation}
\pi_{\theta}(\cdot \mid \hat{x}_{t}, I_{t}, P_{t}, g, s) = D_{\theta}(h_{t}^{a}),
\label{eq:wam-readout}
\end{equation}
where $h^a_t$ is the action expert's final hidden state, $P_t$ is the pose history of the preceding 8 steps. The agent selects an action from this distribution. A flight action yields new observations for reconstruction and the next decision; \textsc{Stop} terminates the episode. 

In the second stage, the reconstructor and encoders remain frozen. For $H$-step prediction supervision, $\hat z_{t+k}=F_\theta(h^u_{t,k})$ decodes the understanding expert's jointly updated future-query states. We optimize $\theta$ for the success criterion in Sec.~\ref{Pre}, with future prediction as auxiliary supervision:
\begin{equation}
\begin{aligned}
\mathcal L_{\mathrm{WAM}}(\theta,\phi)
&=-\mathbb{E}_{\tau\sim\pi_\theta}[R(\tau)]
+\lambda_{\mathrm{pred}}\mathbb E[\ell_{\mathrm{pred}}(t)],\\
\ell_{\mathrm{pred}}(t)&=\frac{1}{|\mathcal V_t|}
\sum_{k\in\mathcal V_t}\|\hat z_{t+k}-z_{t+k}^\star\|_2^2,
\end{aligned}
\label{eq:wam-loss}
\end{equation}
where $z_{t+k}^\star=\operatorname{vec}[\mathcal E_I(I_{t+k})]$ supplies matching future features, and $\lambda_{\mathrm{pred}}>0$ weights the future feature prediction loss. The first expectation is over training rollouts; its gradient is estimated using policy gradients with terminal success $R(\tau)$ as the return. The second averages fixed recorded observation sequences and reconstruction sampling. The set $\mathcal V_t$ contains valid future offsets within $H$ steps of the same episode; its prediction term is zero when empty. Future frames provide supervision only during model training; the real crop never replaces $\hat x_t$.

\subsection{Semantic-Object Alignment}
\label{JOINT}
In Stage III, we unfreeze the reconstructor and jointly optimize $\theta$ and $\phi$ through the closed loop in Figure~\ref{fig:overview_method}(c), while keeping the encoders fixed. At each step, $\hat x_t=G_\phi(I_t,g;\xi_t)$ is generated using diffusion noise $\xi_t$ and conditions the WAM's next action. New observations update the reconstruction before the next decision.

We retain the WAM objective from Sec.~\ref{WAM} and add the reconstruction loss from Sec.~\ref{Recon}:
\begin{equation}
\mathcal L_{\mathrm{joint}}(\theta,\phi)
=\mathcal L_{\mathrm{WAM}}(\theta,\phi)
+\lambda_{\mathrm{rec}}\mathcal L_{\mathrm{rec}}(\phi),
\label{eq:joint-loss}
\end{equation}
where $\lambda_{\mathrm{rec}}>0$. The success objective in Eq.~\eqref{eq:task-success} is already included in $\mathcal L_{\mathrm{WAM}}$ through Eq.~\eqref{eq:wam-loss}. In this stage, the same WAM objective also depends on $\phi$ through the generated image, enabling search gradients to update both modules.

Success feedback uses current-policy rollouts; prediction and reconstruction supervision use their fixed training data. When recomputing action probabilities, we reuse the rollout's diffusion noise and retain gradients through the frozen image encoder and generated image into the reconstructor. The reconstruction loss directly updates $\phi$. Sampled actions, rewards, and environment transitions are not differentiated. Thus, both stages optimize the same search-success criterion, with reconstruction supervision additionally constraining target appearance during joint training.

\section{Experiments}
\label{sec:experiments}
In this section, we conduct experiments on UAV-ON and AerialDojo-200K to evaluate AerialWAM for open-world aerial SemanticOGS in seen scenes and unseen scenes. We also include ablation studies to analyze the semantic-object reconstructor and joint training, reconstruction quality evaluation to assess the generated object images, qualitative analyses to examine search performance in unseen scenes and representative tasks. Finally, we validate AerialWAM in real-world environments, demonstrating its ability to perform this task effectively. 

\subsection{Experimental Setup}
\label{sec:implementation}
\begin{table*}[t]
\centering
\caption{Quantitative results on the seen scenes of UAV-ON and AerialDojo-200K. Results are reported as the mean $\pm$ sample standard deviation over three runs. Bold and underlined values indicate the best and second-best results, respectively.}
\vspace{-0.2cm}
\label{tab:reference-seen}
\begingroup
\fontsize{9}{10.4}\selectfont
\renewcommand{\arraystretch}{1.12}
\setlength{\tabcolsep}{2pt}
\resizebox{\textwidth}{!}{%
\begin{tabular}{@{}l*{10}{r}@{}}
\toprule
\rowcolor{tablehead}
&\multicolumn{5}{c}{UAV-ON}&\multicolumn{5}{c}{AerialDojo-200K}\\
\cmidrule(lr){2-6}\cmidrule(lr){7-11}
\rowcolor{tablehead}
Method & SR$\uparrow$ & OSR$\uparrow$ & FSR$\downarrow$ & SPL$\uparrow$ & DTS$\downarrow$ & SR$\uparrow$ & OSR$\uparrow$ & FSR$\downarrow$ & SPL$\uparrow$ & DTS$\downarrow$\\
\midrule
APEX~\cite{apex} & $11.74_{\pm 0.77}$ & $19.35_{\pm 0.73}$ & $0.65_{\pm 0.09}$ & $9.07_{\pm 0.51}$ & $55.01_{\pm 2.56}$ & $7.91_{\pm 0.85}$ & $12.20_{\pm 0.68}$ & $0.55_{\pm 0.08}$ & $5.31_{\pm 0.10}$ & $15.93_{\pm 1.37}$\\
GPT-5.6 Sol~\cite{openai_gpt56sol} & $12.29_{\pm 1.56}$ & $19.48_{\pm 1.16}$ & $0.60_{\pm 0.23}$ & $6.33_{\pm 0.13}$ & $44.63_{\pm 2.99}$ & $7.12_{\pm 0.90}$ & $11.07_{\pm 1.41}$ & $0.56_{\pm 0.12}$ & $4.43_{\pm 0.26}$ & $15.43_{\pm 0.64}$\\
OpenFly~\cite{openfly} & $13.51_{\pm 0.85}$ & $20.98_{\pm 1.54}$ & $0.56_{\pm 0.12}$ & $7.67_{\pm 0.48}$ & $54.96_{\pm 3.50}$ & $8.70_{\pm 1.04}$ & $15.14_{\pm 1.37}$ & $0.77_{\pm 0.36}$ & $7.80_{\pm 0.76}$ & $14.80_{\pm 1.10}$\\
ANWM~\cite{anwm} & $14.80_{\pm 0.97}$ & $19.28_{\pm 0.92}$ & $\underline{0.31}_{\pm 0.11}$ & $6.93_{\pm 0.75}$ & $42.37_{\pm 1.38}$ & $9.15_{\pm 1.36}$ & $15.37_{\pm 1.04}$ & $0.70_{\pm 0.26}$ & $8.13_{\pm 0.70}$ & $14.20_{\pm 0.76}$\\
AeroAct~\cite{aeroact} & $\underline{25.25}_{\pm 2.67}$ & $\underline{33.13}_{\pm 2.45}$ & $\underline{0.31}_{\pm 0.04}$ & $\underline{16.37}_{\pm 0.86}$ & $\underline{36.27}_{\pm 1.07}$ & $\underline{19.77}_{\pm 1.19}$ & $\underline{29.49}_{\pm 1.48}$ & $\underline{0.49}_{\pm 0.05}$ & $\underline{14.39}_{\pm 0.65}$ & $\underline{13.73}_{\pm 0.97}$\\
\midrule
\rowcolor{oursblue}
\textbf{AerialWAM} & $\textbf{34.62}_{\pm 0.60}$ & $\textbf{38.09}_{\pm 0.93}$ & $\textbf{0.10}_{\pm 0.01}$ & $\textbf{22.89}_{\pm 0.34}$ & $\textbf{29.88}_{\pm 0.55}$ & $\textbf{28.02}_{\pm 0.52}$ & $\textbf{36.05}_{\pm 1.53}$ & $\textbf{0.29}_{\pm 0.07}$ & $\textbf{27.02}_{\pm 0.60}$ & $\textbf{5.44}_{\pm 0.08}$\\
\bottomrule
\end{tabular}%
}
\endgroup
\end{table*}

\begin{table*}[t]
\centering
\caption{Generalization results on the unseen scenes of UAV-ON and AerialDojo-200K. Results are reported as the mean $\pm$ sample standard deviation over three runs. Bold and underlined values indicate the best and second-best results, respectively.}
\vspace{-0.2cm}
\label{tab:reference-unseen}
\begingroup
\fontsize{9}{10.4}\selectfont
\renewcommand{\arraystretch}{1.12}
\setlength{\tabcolsep}{2pt}
\resizebox{\textwidth}{!}{%
\begin{tabular}{@{}l*{10}{r}@{}}
\toprule
\rowcolor{tablehead}
&\multicolumn{5}{c}{UAV-ON}&\multicolumn{5}{c}{AerialDojo-200K}\\
\cmidrule(lr){2-6}\cmidrule(lr){7-11}
\rowcolor{tablehead}
Method & SR$\uparrow$ & OSR$\uparrow$ & FSR$\downarrow$ & SPL$\uparrow$ & DTS$\downarrow$ & SR$\uparrow$ & OSR$\uparrow$ & FSR$\downarrow$ & SPL$\uparrow$ & DTS$\downarrow$\\
\midrule
APEX~\cite{apex} & $8.40_{\pm 1.24}$ & $15.18_{\pm 1.69}$ & $0.81_{\pm 0.07}$ & $5.40_{\pm 0.29}$ & $62.65_{\pm 2.67}$ & $15.43_{\pm 1.47}$ & $20.32_{\pm 1.48}$ & $0.32_{\pm 0.03}$ & $11.80_{\pm 0.59}$ & $18.95_{\pm 0.72}$\\
GPT-5.6 Sol~\cite{openai_gpt56sol} & $8.13_{\pm 0.81}$ & $13.55_{\pm 1.24}$ & $0.67_{\pm 0.04}$ & $4.54_{\pm 0.38}$ & $55.13_{\pm 4.29}$ & $6.85_{\pm 0.79}$ & $12.49_{\pm 0.91}$ & $0.83_{\pm 0.08}$ & $4.26_{\pm 0.39}$ & $19.48_{\pm 2.51}$\\
OpenFly~\cite{openfly} & $8.94_{\pm 0.81}$ & $16.80_{\pm 2.05}$ & $0.88_{\pm 0.06}$ & $4.65_{\pm 0.50}$ & $52.73_{\pm 2.77}$ & $21.37_{\pm 0.91}$ & $28.97_{\pm 1.97}$ & $0.35_{\pm 0.03}$ & $20.45_{\pm 1.19}$ & $18.66_{\pm 0.91}$\\
ANWM~\cite{anwm} & $12.47_{\pm 0.94}$ & $15.99_{\pm 0.94}$ & $\underline{0.29}_{\pm 0.09}$ & $5.69_{\pm 0.15}$ & $45.19_{\pm 2.57}$ & $26.86_{\pm 1.26}$ & $31.53_{\pm 1.95}$ & $0.17_{\pm 0.02}$ & $23.71_{\pm 1.08}$ & $17.87_{\pm 0.75}$\\
AeroAct~\cite{aeroact} & $\underline{18.97}_{\pm 1.69}$ & $\underline{27.64}_{\pm 1.63}$ & $0.46_{\pm 0.06}$ & $\underline{12.76}_{\pm 0.78}$ & $\underline{41.65}_{\pm 2.67}$ & $\underline{33.56}_{\pm 2.10}$ & $\underline{36.42}_{\pm 1.47}$ & $\textbf{0.09}_{\pm 0.03}$ & $\underline{27.16}_{\pm 1.03}$ & $\underline{17.33}_{\pm 0.92}$\\
\midrule
\rowcolor{oursblue}
\textbf{AerialWAM} & $\textbf{27.37}_{\pm 0.77}$ & $\textbf{32.79}_{\pm 1.01}$ & $\textbf{0.20}_{\pm 0.01}$ & $\textbf{18.95}_{\pm 0.83}$ & $\textbf{34.55}_{\pm 0.52}$ & $\textbf{37.85}_{\pm 0.57}$ & $\textbf{43.72}_{\pm 0.73}$ & $\underline{0.16}_{\pm 0.01}$ & $\textbf{34.33}_{\pm 0.50}$ & $\textbf{16.82}_{\pm 0.03}$\\
\bottomrule
\end{tabular}%
}
\endgroup
\end{table*}

\textbf{Benchmarks and datasets.}
We evaluate AerialWAM on UAV-ON~\cite{uavon} and AerialDojo-200K~\cite{aerialdojo}. UAV-ON uses held-out tasks from ten training environments for seen-scene evaluation and four held-out environments for unseen-scene evaluation. The success radius is 20 m, and the maximum allowed step is 150. On AerialDojo-200K, we train on Island\_0 and evaluate on 295 held-out tasks in Island\_0 and 443 tasks in the unseen Island\_1. The success radius is 3 m, and the maximum allowed step is 90. Six of the 12 target categories in Island\_1 are absent from training. UAV-ON provides eight actions: forward, left, right, ascend, descend, rotate-left, rotate-right, and stop. AerialDojo-200K omits lateral translations, yielding six actions. Translations use 1\,m steps and yaw uses $15^\circ$ increments. The agent receives four synchronized RGB views (front, left, right, and down) with a history length of $L=8$. Unseen scenes are excluded from training. Each task provides a semantic object description without a reference object image, object coordinates, or route instructions.

\textbf{Baselines.}
We compare with the spatio-semantic representation-based approach APEX~\cite{apex}, the multimodal large model-based approaches GPT-5.6 Sol~\cite{openai_gpt56sol} with the AOA-F framework \cite{uavon} and OpenFly~\cite{openfly}, and the world action models for visual-language navigation ANWM~\cite{anwm} and AeroAct~\cite{aeroact}. Training baselines use the benchmark data split and the same four-view observation and benchmark-specific action interfaces; GPT-5.6 Sol is evaluated zero-shot with the benchmark prompt. We exclude baselines without publicly available code, such as OctMem-Agent~\citep{zhou2026octmem}. More details are shown in the Appendix.

\textbf{Hyperparameters.}
All input encoders remain frozen. The understanding expert uses Qwen3-VL-2B, frozen except for layers 26 and 27, from a 10{,}000-step checkpoint. The action expert is a 30-layer transformer from a 20{,}000-step checkpoint. Its history length is $L=8$. Stage~I trains the condition adapter, denoiser, and visual decoder using Eq.~(6), with $\lambda_{\mathrm{img}}=0.2$. Stage~II freezes the reconstructor and trains the WAM using Eq.~(11), with $\lambda_{\mathrm{pred}}=0.25$, $H=8$, and learning rate $10^{-6}$. Stage~III jointly trains both modules using Eq.~(12), with $\lambda_{\mathrm{rec}}=0.35$. Joint training reuses the reconstruction noise from rollouts and propagates gradients through the generated image and frozen visual encoder to update the reconstructor. Detailed parameters are given in the Appendix.

\begin{table*}[t]
\centering
\small
\renewcommand{\arraystretch}{1.08}
\setlength{\tabcolsep}{0pt}

\caption{
Ablation studies on the seen and unseen scenes of AerialDojo-200K.
\textit{WAM Training} trains the two-expert WAM without reconstruction.
\textit{Recons. + WAM Training} trains only the WAM with the semantic-object reconstructor frozen.
\textit{Recons. + Joint Training} jointly trains the WAM and the reconstructor. Results are reported as mean $\pm$ standard deviation over three runs.
}
\vspace{-0.2cm}
\label{tab:ablations}

\begin{tabular}{@{}
    >{\raggedright\arraybackslash}p{.10\textwidth}
    >{\centering\arraybackslash}p{.12\textwidth}
    >{\centering\arraybackslash}p{.16\textwidth}
    >{\columncolor{oursblue}\centering\arraybackslash}p{.17\textwidth}
    >{\centering\arraybackslash}p{.12\textwidth}
    >{\centering\arraybackslash}p{.16\textwidth}
    >{\columncolor{oursblue}\centering\arraybackslash}p{.17\textwidth}
@{}}
\toprule
\rowcolor{tablehead}
& \multicolumn{3}{c}{Seen scenes}
& \multicolumn{3}{c}{Unseen scenes} \\
\cmidrule(lr){2-4}\cmidrule(lr){5-7}

\rowcolor{tablehead}
Metric
& \shortstack[c]{WAM\\Training}
& \shortstack[c]{Recons. +\\WAM Training}
& \cellcolor{oursblue}
  \shortstack[c]{\textbf{Recons. +}\\\textbf{Joint Training}}
& \shortstack[c]{WAM\\Training}
& \shortstack[c]{Recons. +\\WAM Training}
& \cellcolor{oursblue}
  \shortstack[c]{\textbf{Recons. +}\\\textbf{Joint Training}} \\
\midrule

SR$\uparrow$
& $2.03_{\pm 0.59}$
& $\underline{26.21}_{\pm 0.39}$
& $\mathbf{28.02}_{\pm 0.52}$
& $1.13_{\pm 0.00}$
& $\underline{10.38}_{\pm 0.60}$
& $\mathbf{37.85}_{\pm 0.57}$ \\

OSR$\uparrow$
& $4.29_{\pm 0.52}$
& $\underline{34.01}_{\pm 0.98}$
& $\mathbf{36.05}_{\pm 1.53}$
& $1.96_{\pm 0.26}$
& $\underline{13.62}_{\pm 0.73}$
& $\mathbf{43.72}_{\pm 0.73}$ \\

FSR$\downarrow$
& $1.18_{\pm 0.43}$
& $\underline{0.30}_{\pm 0.02}$
& $\mathbf{0.29}_{\pm 0.07}$
& $0.73_{\pm 0.23}$
& $\underline{0.31}_{\pm 0.03}$
& $\mathbf{0.16}_{\pm 0.01}$ \\

SPL$\uparrow$
& $1.92_{\pm 0.45}$
& $\underline{24.56}_{\pm 0.56}$
& $\mathbf{27.02}_{\pm 0.60}$
& $1.04_{\pm 0.13}$
& $\underline{9.75}_{\pm 0.54}$
& $\mathbf{34.33}_{\pm 0.50}$ \\

DTS$\downarrow$
& $13.28_{\pm 0.09}$
& $\underline{6.10}_{\pm 0.05}$
& $\mathbf{5.44}_{\pm 0.08}$
& $\underline{16.98}_{\pm 0.04}$
& $41.81_{\pm 0.02}$
& $\mathbf{16.82}_{\pm 0.03}$ \\

\bottomrule
\end{tabular}
\vspace{-0.2cm}
\end{table*}
\begin{figure*}[t]
\centering
\includegraphics[width=\linewidth]{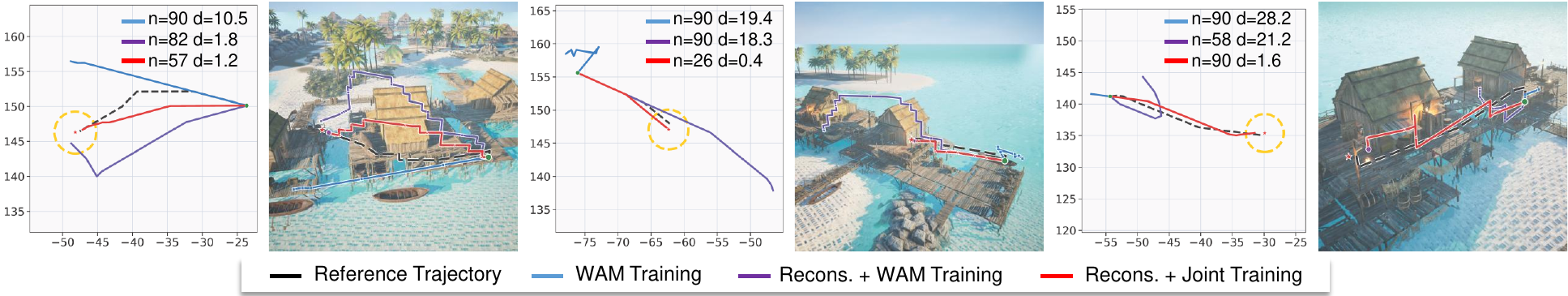}
\caption{Qualitative ablation results on unseen scenes of AerialDojo-200K. Each pair shows top-down (left) and 3D (right) views of the trajectories. Here, $n$ denotes the number of executed flight steps, and $d$ denotes the final distance to the object (DTS), measured in meters.}
\label{fig3}
\vspace{-0.3cm}
\end{figure*}

\textbf{Evaluation metrics.}
Following UAV-ON~\cite{uavon} and AerialDojo-200K~\cite{aerialdojo}, we use Success Rate (SR), Oracle Success Rate (OSR), success weighted by path length (SPL), and final distance to the object (DTS) for evaluation. SR measures successful active termination, whereas OSR measures whether the agent enters the object region at any point during an episode. SPL combines task success and path efficiency. To characterize reaching the object region without successful completion, we additionally use $\mathrm{FSR}=\frac{\mathrm{OSR}-\mathrm{SR}}{\mathrm{SR}}$. FSR complements SR and OSR, which provide a better assessment of object-identification accuracy. SR, OSR, and SPL are expressed as percentages, and DTS is measured in meters.

\subsection{Quantitative Analysis in Seen Scenes}
Table~\ref{tab:reference-seen} shows the quantitative results on the seen scenes of UAV-ON and AerialDojo-200K. Compared with AeroAct, AerialWAM improves SR by 9.37 points and 8.25 points on UAV-ON and AerialDojo-200K, respectively, while reducing FSR from 0.31/0.49 to 0.10/0.29. These coupled gains indicate more successful completions and fewer reached-but-unsuccessful episodes per run, supporting the use of reconstructed object cues for termination decisions.

The same experiment evaluates exploration efficiency. Compared with AeroAct, SPL improves by 6.52 points and 12.63 points, accompanied by OSR gains of 4.96 and 6.56 percentage points. Higher object-reaching rates and success-weighted path efficiency support maintaining an explicit object condition through the observation-reconstruction-action loop to guide sustained search.

\subsection{Generalization Analysis in Unseen Scenes}
Table~\ref{tab:reference-unseen} shows generalization results in unseen scenes on UAV-ON and AerialDojo-200K. On UAV-ON, AerialWAM achieves 27.37\% SR, exceeding AeroAct by a margin of 8.40 points. SPL increases from 12.76\% to 18.95\%, while FSR decreases from 0.46 to 0.20. These improvements extend both successful exploration and reliable stopping to unseen UAV-ON scenes.

On AerialDojo-200K, SR and OSR reach 37.85\% and 43.72\%, exceeding AeroAct by 4.29 and 7.30 points; SPL increases from 27.16\% to 34.33\%. FSR also remains relatively low (0.16 vs.\ 0.09 for AeroAct). The advantage, therefore, lies primarily in target discovery and successful search, with incomplete transfer of stopping reliability.

\begin{table}[t]
\centering\small
\caption{Semantic-object reconstruction quality at different progress on AerialDojo-200K. PSNR, SSIM, and LPIPS are reported as the mean $\pm$ standard deviation across test images. FID is computed over each image set. Bold and underlined values indicate the best and second-best results within each split, respectively. Progress denotes normalized episode progress.}
\vspace{-0.2cm}
\label{tab:reconstruction-progress}
\setlength{\tabcolsep}{0pt}
\begin{tabular}{@{}>{\raggedright\arraybackslash}p{.17\columnwidth}>{\raggedleft\arraybackslash}p{.23\columnwidth}*{3}{>{\raggedleft\arraybackslash}p{.20\columnwidth}}@{}}
\toprule
\rowcolor{tablehead}
Progress & PSNR$\uparrow$ & SSIM$\uparrow$ & LPIPS$\downarrow$ & FID$\downarrow$\\
\midrule
\rowcolor{tablesection}
\multicolumn{5}{c}{Seen scenes}\\
\midrule
0\% & $8.87_{\pm 2.35}$ & $0.15_{\pm 0.08}$ & $0.81_{\pm 0.06}$ & 233.66\\
25\% & $\underline{10.77}_{\pm 1.55}$ & $0.17_{\pm 0.04}$ & $0.73_{\pm 0.06}$ & 219.56\\
50\% & $10.24_{\pm 1.86}$ & $\underline{0.19}_{\pm 0.07}$ & $\underline{0.70}_{\pm 0.05}$ & 195.30\\
75\% & $10.65_{\pm 1.82}$ & $0.18_{\pm 0.06}$ & $0.70_{\pm 0.07}$ & \underline{191.03}\\
100\% & $\textbf{11.07}_{\pm 2.41}$ & $\textbf{0.24}_{\pm 0.10}$ & $\textbf{0.67}_{\pm 0.08}$ & \textbf{187.57}\\
\midrule
\rowcolor{tablesection}
\multicolumn{5}{c}{Unseen scenes}\\
\midrule
0\% & $\underline{10.66}_{\pm 1.19}$ & $0.17_{\pm 0.06}$ & $0.75_{\pm 0.07}$ & 288.94\\
25\% & $10.21_{\pm 1.52}$ & $0.24_{\pm 0.03}$ & $0.75_{\pm 0.06}$ & 302.27\\
50\% & $9.98_{\pm 2.16}$ & $0.21_{\pm 0.07}$ & $\underline{0.69}_{\pm 0.07}$ & \textbf{261.59}\\
75\% & $\textbf{11.39}_{\pm 1.80}$ & $\textbf{0.30}_{\pm 0.06}$ & $0.69_{\pm 0.06}$ & 296.51\\
100\% & $10.40_{\pm 2.25}$ & $\underline{0.27}_{\pm 0.06}$ & $\textbf{0.68}_{\pm 0.07}$ & \underline{270.32}\\
\bottomrule
\end{tabular}
\vspace{-0.4cm}
\end{table}

\begin{figure*}[t]
\centering
\includegraphics[width=\linewidth]{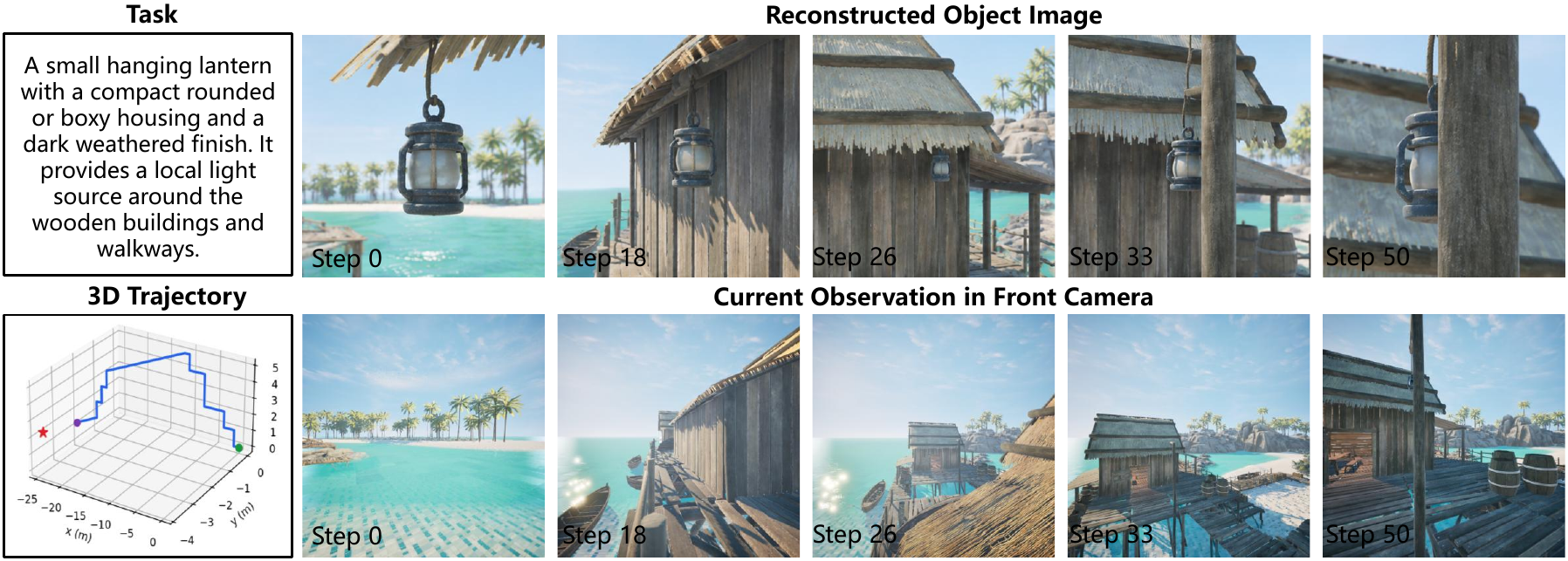}
\caption{Qualitative results of AerialWAM in an unseen scene of AerialDojo-200K. The left column shows the semantic goal of the search object and the 3D flight trajectory. The top row presents object images reconstructed by the semantic-object reconstructor, while the bottom row shows the corresponding front-camera observations along the flight sequence.}
\label{fig4}
\vspace{-0.2cm}
\end{figure*}

\subsection{Ablation Studies}
\label{sec:component-ablations}
Table~\ref{tab:ablations} compares three training configurations on the seen and unseen scenes of AerialDojo-200K. \textit{WAM Training} trains the two-expert WAM without reconstruction. \textit{Recons. + WAM Training} trains the WAM with a frozen, separately trained semantic-object reconstructor. \textit{Recons. + Joint Training} jointly updates the WAM and the reconstructor. Training with the frozen reconstructor raises seen/unseen SR from 2.03\%/1.13\% to 26.21\%/10.38\% and reduces FSR from 1.18/0.73 to 0.30/0.31. These results support using reconstructed object images as visual conditions for task completion. However, unseen DTS increases from 16.98 to 41.81\,m, indicating that higher SR is accompanied by a larger average endpoint distance.

Both reconstruction-based variants regenerate the object image after each observation. The frozen reconstructor provides an observation-dependent visual condition throughout search, while joint training also updates its parameters. Compared with \textit{Recons. + WAM Training}, the jointly trained variant improves seen/unseen SR by 1.81/27.47 pp (percentage points) and SPL by 2.46/24.58 pp. Unseen OSR increases from 13.62\% to 43.72\%, while FSR decreases from 0.31 to 0.16 and DTS from 41.81 to 16.82\,m. The jointly trained model achieves higher object-reaching and task-completion rates, with larger gains on unseen scenes.

Figure~\ref{fig3} compares search trajectories under the three training configurations. Compared with \textit{Recons. + WAM Training}, \textit{Recons. + Joint Training} reduces episode lengths from 82 to 57 and from 90 to 26 steps in the first two cases. In the last two cases, endpoint distances decrease from 18.3 to 0.4\,m and from 21.2 to 1.6\,m. The third case requires more flight steps but ends closer to the object, illustrating a trade-off between search duration and endpoint proximity.

\subsection{Reconstruction Quality Evaluation}
\label{sec:reconstruction-quality}
Table~\ref{tab:reconstruction-progress} shows the semantic-object reconstruction quality at different progress on AerialDojo-200K. On seen scenes, PSNR increases from 8.87 to 11.07\,dB, SSIM from 0.15 to 0.24, and LPIPS decreases from 0.81 to 0.67. The final checkpoint is best across all four metrics, indicating improved agreement with reference object images.

On unseen scenes, SSIM improves from 0.17 to 0.27, and LPIPS decreases from 0.75 to 0.68, although PSNR falls from 10.66 to 10.40\,dB. These structural and perceptual gains provide complementary evidence for the reconstructor's role in supplying an object-centered visual condition for exploration and stopping.

\subsection{Qualitative Analysis}
Figure~\ref{fig4} shows qualitative results of AerialWAM in an unseen scene of AerialDojo-200K. At Step~0, AerialWAM already depicts the dark hanging lantern specified by the task. The lantern remains recognizable across subsequent reconstructions despite changing viewing conditions, providing a consistent object reference for recognition and stopping. As new observations reveal wooden walls, roofs, and supporting posts, the reconstructed images incorporate these scene elements around the lantern. The final reconstruction also captures partial occlusion by a foreground post. These observation-conditioned updates supply the world action model with both target appearance and changing local context, connecting the semantic goal to subsequent exploration decisions through the reconstruction-action loop.

\begin{figure}[t]
\centering
\includegraphics[width=\linewidth]{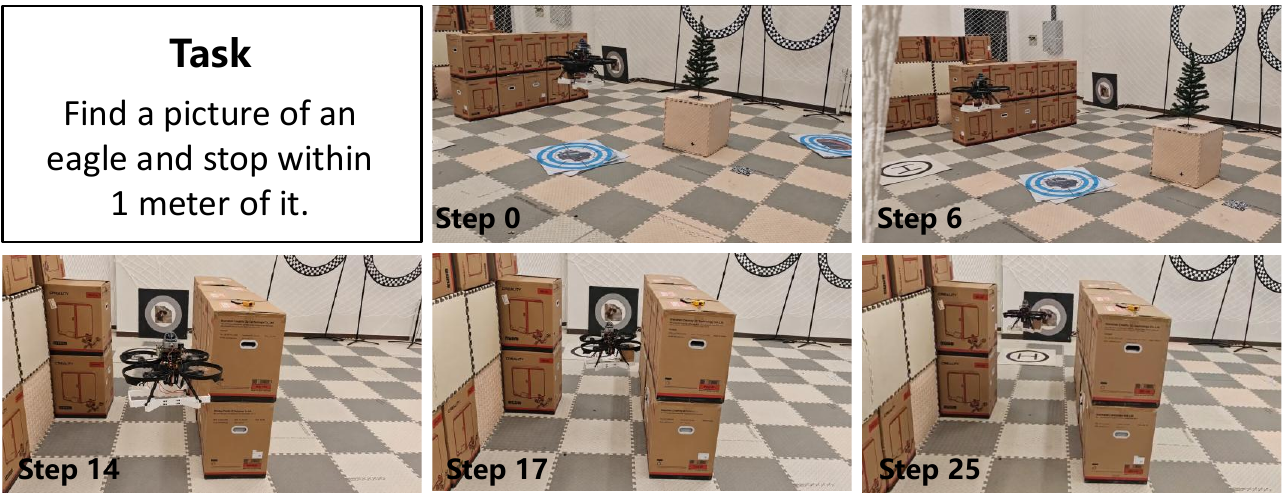}
\caption{Real-world experiment of AerialWAM in an indoor environment. Snapshots show the UAV's search and approach to the object among box obstacles.}
\label{fig5}
\vspace{-0.3cm}
\end{figure}

\subsection{Real-world Experiments}
Figure~\ref{fig5} presents a preliminary real-world feasibility demonstration of AerialWAM without human intervention in an indoor environment with stacked box obstacles. The UAV is tasked with locating an eagle picture and stopping within 1\,m of it. The snapshots illustrate execution of the search-and-approach sequence on a physical platform. This demonstration complements the simulation experiments by illustrating physical feasibility; deployment robustness remains a subject for future systematic evaluation.

\section{Conclusion}
We presented AerialWAM, which couples semantic-object reconstruction and an aerial world action model through a jointly trained closed loop to guide exploration and stopping. Experiments on UAV-ON and AerialDojo-200K demonstrate improved search success and efficiency, supporting reconstruction-driven semantic-object alignment for aerial search. Future work will focus on improving stopping reliability in unseen environments and reducing the computational cost of online reconstruction.
\clearpage
{
    \small
    \bibliographystyle{ieeenat_fullname}
    \bibliography{main}

@String(AAAI = {AAAI})

@misc{chen2026airhunt,
  title         = {{AirHunt}: Bridging VLM Semantics and Continuous Planning for Efficient Aerial Object Navigation},
  author        = {Chen, Xuecheng and Liu, Zongzhuo and Ma, Jianfa and Du, Bang and Zhang, Tiantian and Wang, Xueqian and Zhou, Boyu},
  year          = {2026},
  eprint        = {2601.12742},
  archivePrefix = {arXiv},
  primaryClass  = {cs.RO}
}

@inproceedings{zhou2026octmem,
  title     = {Memory-Augmented Scene Understanding and Exploration for Open-World Aerial Object-Goal Navigation},
  author    = {Zhou, Jiacong and Miao, Jiaxu and Lin, Yourun and Wang, Xianyun and Xiao, Jun and Yu, Jun},
  booktitle = {Proceedings of the IEEE/CVF Conference on Computer Vision and Pattern Recognition},
  pages     = {21616--21626},
  year      = {2026}
}

@inproceedings{bi2026motus,
  title     = {Motus: A Unified Latent Action World Model},
  author    = {Bi, Hongzhe and Tan, Hengkai and Xie, Shenghao and Wang, Zeyuan and Huang, Shuhe and Liu, Haitian and Zhao, Ruowen and Feng, Yao and Xiang, Chendong and Rong, Yinze and Zhao, Hongyan and Liu, Hanyu and Su, Zhizhong and Ma, Lei and Su, Hang and Zhu, Jun},
  booktitle = {Proceedings of the IEEE/CVF Conference on Computer Vision and Pattern Recognition},
  pages     = {35101--35113},
  year      = {2026}
}

@inproceedings{pardyl2025flysearch,
  title     = {FlySearch: Exploring How Vision-Language Models Explore},
  author    = {Pardyl, Adam and Matuszek, Dominik and Przebieracz, Mateusz and Cygan, Marek and Zieli{\'n}ski, Bartosz and Wolczyk, Maciej},
  booktitle = {Advances in Neural Information Processing Systems},
  volume    = {38},
  year      = {2025},
  doi       = {10.52202/085713-5594}
}

@misc{kim2025raven,
  title         = {{RAVEN}: Resilient Aerial Navigation via Open-Set Semantic Memory and Behavior Adaptation},
  author        = {Kim, Seungchan and Alama, Omar and Kurdydyk, Dmytro and Keller, John and Keetha, Nikhil and Wang, Wenshan and Bisk, Yonatan and Scherer, Sebastian},
  year          = {2025},
  eprint        = {2509.23563},
  archivePrefix = {arXiv}
}

@misc{gai2026ussnav,
  title         = {{USS-Nav}: Unified Spatio-Semantic Scene Graph for Lightweight UAV Zero-Shot Object Navigation},
  author        = {Gai, Weiqi and Gao, Yuman and Zhou, Yuan and Xie, Yufan and Liu, Zhiyang and Wu, Yuze and Zhou, Xin and Gao, Fei and Meng, Zhijun},
  year          = {2026},
  eprint        = {2602.00708},
  archivePrefix = {arXiv}
}

@misc{james2026goalswarm,
  title         = {{GoalSwarm}: Multi-UAV Semantic Coordination for Open-Vocabulary Object Navigation},
  author        = {James, MoniJesu Wonders and Habel, Amir Atef and Fedoseev, Aleksey and Tsetserokou, Dzmitry},
  year          = {2026},
  eprint        = {2603.12908},
  archivePrefix = {arXiv}
}

@inproceedings{zhu2025uwm,
  title     = {Unified World Models: Coupling Video and Action Diffusion for Pretraining on Large Robotic Datasets},
  author    = {Zhu, Chuning and Yu, Raymond and Feng, Siyuan and Burchfiel, Benjamin and Shah, Paarth and Gupta, Abhishek},
  booktitle = {Proceedings of Robotics: Science and Systems},
  year      = {2025},
  doi       = {10.15607/RSS.2025.XXI.015}
}

@article{song2026reconvla,
  title   = {{ReconVLA}: Reconstructive Vision-Language-Action Model as Effective Robot Perceiver},
  author  = {Song, Wenxuan and Zhou, Ziyang and Zhao, Han and Chen, Jiayi and Ding, Pengxiang and Yan, Haodong and Huang, Yuxin and Tang, Feilong and Wang, Donglin and Li, Haoang},
  journal = {Proceedings of the AAAI Conference on Artificial Intelligence},
  volume  = {40},
  number  = {22},
  pages   = {18549--18557},
  year    = {2026},
  doi     = {10.1609/aaai.v40i22.38921}
}

@inproceedings{wang2025openuav,
  title = {Towards Realistic {UAV} Vision-Language Navigation: Platform, Benchmark, and Methodology},
  author = {Wang, Xiangyu and Yang, Donglin and Wang, Ziqin and Kwan, Hohin and Chen, Jinyu and Wu, Wenjun and Li, Hongsheng and Liao, Yue and Liu, Si},
  booktitle = {International Conference on Learning Representations},
  year = {2025}
}

@misc{ji2025cityavos,
  title = {Towards Autonomous {UAV} Visual Object Search in City Space: Benchmark and Agentic Methodology},
  author = {Ji, Yatai and Zhu, Zhengqiu and Zhao, Yong and Liu, Beidan and Gao, Chen and Zhao, Yihao and Qiu, Sihang and Hu, Yue and Yin, Quanjun and Li, Yong},
  year = {2025},
  eprint = {2505.08765},
  howpublished = {arXiv preprint arXiv:2505.08765},
  archivePrefix = {arXiv},
  primaryClass = {cs.CV}
}

@misc{feng2026evolvingagent,
  title = {{EvolvingAgent}: Curriculum Self-evolving Agent with Continual World Model for Long-Horizon Tasks},
  author = {Feng, Tongtong and Wang, Xin and Zhou, Zekai and Wang, Ren and Zhan, Yuwei and Li, Guangyao and Li, Qing and Zhu, Wenwu},
  year = {2026},
  note = {Version 3; first posted in 2025},
  eprint = {2502.05907},
  howpublished = {arXiv preprint arXiv:2502.05907},
  archivePrefix = {arXiv},
  primaryClass = {cs.RO}
}

@inproceedings{ho2020ddpm,
  title = {Denoising Diffusion Probabilistic Models},
  author = {Ho, Jonathan and Jain, Ajay and Abbeel, Pieter},
  booktitle = {Advances in Neural Information Processing Systems},
  volume = {33},
  pages = {6840--6851},
  year = {2020}
}

@inproceedings{rombach2022ldm,
  title = {High-Resolution Image Synthesis with Latent Diffusion Models},
  author = {Rombach, Robin and Blattmann, Andreas and Lorenz, Dominik and Esser, Patrick and Ommer, Bj{\"o}rn},
  booktitle = {Proceedings of the IEEE/CVF Conference on Computer Vision and Pattern Recognition},
  pages = {10684--10695},
  year = {2022}
}

@inproceedings{chi2025rog,
  title = {Empowering World Models with Reflection for Embodied Video Prediction},
  author = {Chi, Xiaowei and Fan, Chun-Kai and Zhang, Hengyuan and Qi, Xingqun and Zhang, Rongyu and Chen, Anthony and Chan, Chi-Min and Xue, Wei and Liu, Qifeng and Zhang, Shanghang and Guo, Yike},
  booktitle = {Proceedings of the 42nd International Conference on Machine Learning},
  series = {Proceedings of Machine Learning Research},
  volume = {267},
  pages = {10383--10410},
  year = {2025}
}

@misc{fan2026mobilewam,
  title = {{MobileWAM}: Bridging World Action Models to Mobile Manipulation with Chain-of-Foresight},
  author = {Fan, Zehua and He, Junjie and Song, Wenxuan and Wang, Xi and Lyu, Wenqi and Zhao, Linge and Li, Fuhao and You, Zihan and Yang, Yifei and Xu, Kaiming and Jiang, Qi and Jiang, Yue and Li, Haoang and Chi, Cheng and Gao, Feng and Li, Bailin and Wang, Yan},
  year = {2026},
  eprint = {2608.04657},
  howpublished = {arXiv preprint arXiv:2608.04657},
  archivePrefix = {arXiv},
  primaryClass = {cs.CV}
}

@inproceedings{uavon,
  author = {Xiao, Jianqiang and Sun, Yuexuan and Shao, Yixin and Gan, Boxi and Liu, Rongqiang and Wu, Yanjin and Guan, Weili and Deng, Xiang},
  title = {{UAV-ON}: A Benchmark for Open-World Object Goal Navigation with Aerial Agents},
  booktitle = {Proceedings of the 33rd ACM International Conference on Multimedia},
  pages = {13023--13029},
  year = {2025}
}

@article{aerialdojo,
  author = {Feng, Tongtong and Wang, Xin and Hou, Haoran and Wang, Ren and Wang, Weiran and Zhu, Shaokai and Jia, Ziqi and Wang, Hao and Zhan, Yu-Wei and Wu, Zongyuan and Cui, Jinghao and Zhu, Wenwu},
  title = {{AerialDojo-200K}: A Large-Scale Benchmark Suite for Open-World Aerial Object-Goal Search},
  journal = {arXiv preprint arXiv:2609.36066},
  year = {2026}
}

@inproceedings{apex,
  author = {Zhang, Daoxuan and Chen, Ping and Xia, Xiaobo and Su, Xiu and Zhen, Ruichen and Xiao, Jianqiang and Yang, Shuo},
  title = {{APEX}: A Decoupled Memory-based Explorer for Asynchronous Aerial Object Goal Navigation},
  booktitle = {Proceedings of the IEEE/CVF Conference on Computer Vision and Pattern Recognition},
  pages = {15232--15242},
  year = {2026}
}

@inproceedings{openfly,
  author = {Gao, Yunpeng and Li, Chenhui and You, Zhongrui and Liu, Junli and Li, Zhen and Chen, Pengan and Chen, Qizhi and Tang, Zhonghan and Wang, Liansheng and Yang, Penghui and Tang, Yiwen and Tang, Yuhang and Liang, Shuai and Zhu, Songyi and Xiong, Ziqin and Su, Yifei and Ye, Xinyi and Li, Jianan and Ding, Yan and Wang, Dong and Li, Xuelong and Wang, Zhigang and Zhao, Bin},
  title = {{OpenFly}: A Comprehensive Platform for Aerial Vision-Language Navigation},
  booktitle = {International Conference on Learning Representations},
  year = {2026},
  url = {https://openreview.net/forum?id=OKm3w71ymP}
}

@article{anwm,
  author = {Zhang, Weichen and Tang, Peizhi and Zeng, Xin and Man, Fanhang and Yu, Shiquan and Dai, Zichao and Zhao, Baining and Chen, Hongjin and Shang, Yu and Wu, Wei and Gao, Chen and Chen, Xinlei and Wang, Xin and Li, Yong and Zhu, Wenwu},
  title = {Aerial World Model for Long-horizon Visual Generation and Navigation in {3D} Space},
  journal = {arXiv preprint arXiv:2512.21887},
  year = {2025}
}

@article{aeroact,
  author = {Zhang, Xinhong and Zhu, Qiyuan and Huang, Yubo and Chen, Haolin and Wang, Runqing and Mo, Yuhao and Chen, Zhongxin and Hu, Yu and Wang, Xinjiang and Sun, Jian and Wang, Gang},
  title = {{AeroAct}: Action-Centered World-Action Models for Language-Conditioned Quadrotor Flight},
  journal = {arXiv preprint arXiv:2607.14997},
  year = {2026}
}

@misc{worldvln,
  author = {Zhao, Baining and Xu, Jiacheng and Feng, Weicheng and Zhang, Xin and Wang, Zhaolu and Wang, Haoyang and Ji, Shilong and Wang, Ziyou and Fang, Jianjie and Zheng, Zhiheng and Zhang, Weichen and Shang, Yu and Wu, Wei and Gao, Chen and Chen, Xinlei and Li, Yong},
  title = {{WorldVLN}: Autoregressive World Action Model for Aerial Vision-Language Navigation},
  year = {2026}
}

@misc{worldfly,
  author = {Zheng, Shengtao and Li, Kai and Zhang, Weichen and Meng, Yu and Gao, Chen and Chen, Xinlei and Li, Yong and Zhang, Xiao-Ping},
  title = {{WorldFly}: A World-Model-Based Vision-Language-Action Model for {UAV} Navigation},
  year = {2026}
}

@misc{openai_gpt56sol,
  author = {{OpenAI}},
  title = {{GPT-5.6 Sol Model}},
  howpublished = {OpenAI API documentation},
  year = {2026},
  note = {Accessed November 14, 2026}
}

@article{feng2026self,
  title={Self-evolving embodied AI},
  author={Feng, Tongtong and Wang, Xin and Zhu, Wenwu},
  journal={National Science Review},
  volume={13},
  number={21},
  pages={nwag662},
  year={2026},
  publisher={Oxford University Press}
}

@article{feng2025evolvingagent,
  title={EvolvingAgent: Curriculum Self-evolving Agent with Continual World Model for Long-Horizon Tasks},
  author={Feng, Tongtong and Wang, Xin and Zhou, Zekai and Wang, Ren and Zhan, Yuwei and Li, Guangyao and Li, Qing and Zhu, Wenwu},
  journal={arXiv preprint arXiv:2502.05907},
  year={2025}
}

@book{wang2026autonomous,
  title={Autonomous Embodied AI: Towards Self-evolving Intelligence},
  author={Wang, Xin and Feng, Tongtong and Liu, Huaping and Zhu, Wenwu},
  year={2026},
  publisher={Springer Nature}
}

@inproceedings{feng2026u2udata+,
  title={U2UData+: A scalable swarm UAVs autonomous flight dataset for embodied long-horizon tasks},
  author={Feng, Tongtong and Wang, Xin and Han, Feilin and Zhang, Leping and Zhu, Wenwu},
  booktitle={Proceedings of the AAAI Conference on Artificial Intelligence},
  volume={40},
  number={3},
  pages={1792--1800},
  year={2026}
}

@article{feng2025embodied,
  title={Embodied ai: From llms to world models [feature]},
  author={Feng, Tongtong and Wang, Xin and Jiang, Yu-Gang and Zhu, Wenwu},
  journal={IEEE Circuits and Systems Magazine},
  volume={25},
  number={4},
  pages={14--37},
  year={2025},
  publisher={IEEE}
}

@inproceedings{feng2024u2udata,
  title={U2udata: A large-scale cooperative perception dataset for swarm uavs autonomous flight},
  author={Feng, Tongtong and Wang, Xin and Han, Feilin and Zhang, Leping and Zhu, Wenwu},
  booktitle={Proceedings of the 32nd ACM International Conference on Multimedia},
  pages={7600--7608},
  year={2024}
}

@inproceedings{han2024u2usim,
  title={U2usim-a uav telepresence simulation platform with multi-agent sensing and dynamic environment},
  author={Han, Feilin and Zhang, Leping and Wang, Xin and Zhao, Ke-Ao and Zhong, Ying and Su, Ziyi and Feng, Tongtong and Zhu, Wenwu},
  booktitle={Proceedings of the 32nd ACM International Conference on Multimedia},
  pages={11258--11260},
  year={2024}
}
}
\end{document}